\documentclass[11pt,letterpaper]{article}
\usepackage[T1]{fontenc}
\usepackage{tgtermes,amsmath,amssymb,microtype,graphicx,booktabs,geometry,caption,fancyhdr,titlesec,algorithm,algorithmic}
\usepackage[scale=.9]{tgheros}
\usepackage[table]{xcolor}
\usepackage[round,authoryear]{natbib}
\usepackage{hyperref}
\usepackage{tikz,float}
\definecolor{sea}{HTML}{00776E}
\definecolor{ink}{HTML}{183248}
\definecolor{fog}{HTML}{EAF1F5}
\definecolor{slate}{HTML}{50657A}
\hypersetup{colorlinks=true,linkcolor=sea,citecolor=sea,urlcolor=sea,pdftitle={SceneRecode: Metric Grounding and Spatial Refinement},pdfauthor={Lin Chen, Nuo Chen, Shuhui Bu}}
\titleformat{\section}{\sffamily\Large\bfseries\color{ink}}{\thesection}{.65em}{}
\titleformat{\subsection}{\sffamily\large\bfseries\color{sea}}{\thesubsection}{.6em}{}
\titleformat{\subsubsection}{\sffamily\normalsize\bfseries\color{ink}}{\thesubsubsection}{.55em}{}
\titlespacing*{\section}{0pt}{12pt}{6pt}\titlespacing*{\subsection}{0pt}{10pt}{5pt}
\titlespacing*{\subsubsection}{0pt}{7pt}{3pt}
\graphicspath{{figures/}}
\makeatletter\let\rowinput\@@input\makeatother
\newcommand{\ours}{SceneRecode}
\newcommand{\head}[1]{\textbf{#1}\enspace}
\newcommand{\best}[1]{\textcolor{sea}{\textbf{#1}}}
\newcommand{\second}[1]{\underline{#1}}
\definecolor{markgold}{HTML}{FFDE57}
\definecolor{markblue}{HTML}{33F4EA}
\definecolor{loss}{HTML}{AB451F}
\newcommand{\marked}[3]{%
\begin{tikzpicture}[baseline=(picbox.center)]
\node[inner sep=0pt,outer sep=0pt,anchor=south west] (picbox) at (0,0) {\includegraphics[width=#1]{#2}};
\begin{scope}[x={(picbox.south east)},y={(picbox.north west)}]
#3
\end{scope}
\end{tikzpicture}}

\newcommand{\pin}[5]{\draw[black,line width=2.4pt] (#2,{1-#3})--(#4,{1-#5});\draw[markgold,-latex,line width=1.2pt] (#2,{1-#3})--(#4,{1-#5});\node[draw=ink,fill=markgold,circle,inner sep=.5pt,minimum size=9pt,font=\sffamily\bfseries\scriptsize,text=ink] at (#2,{1-#3}) {#1};}
\newcommand{\heropanel}{\includegraphics[width=.99\linewidth]{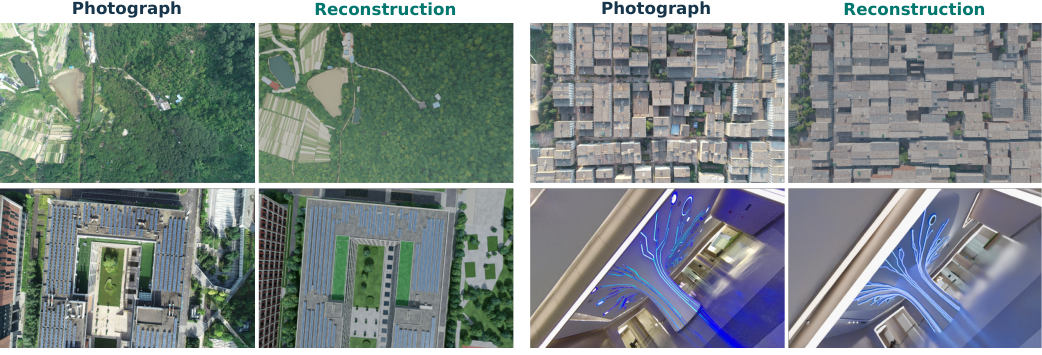}}
\newcommand{\boundarypanel}{\includegraphics[width=\linewidth]{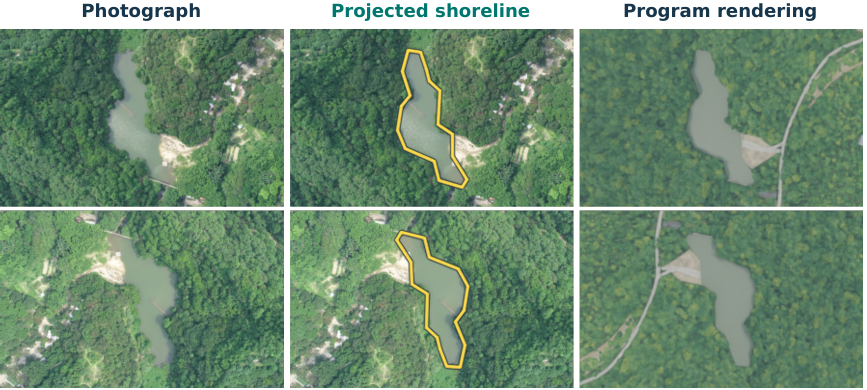}}

\newcommand{\measurementpanel}{\includegraphics[width=.97\linewidth]{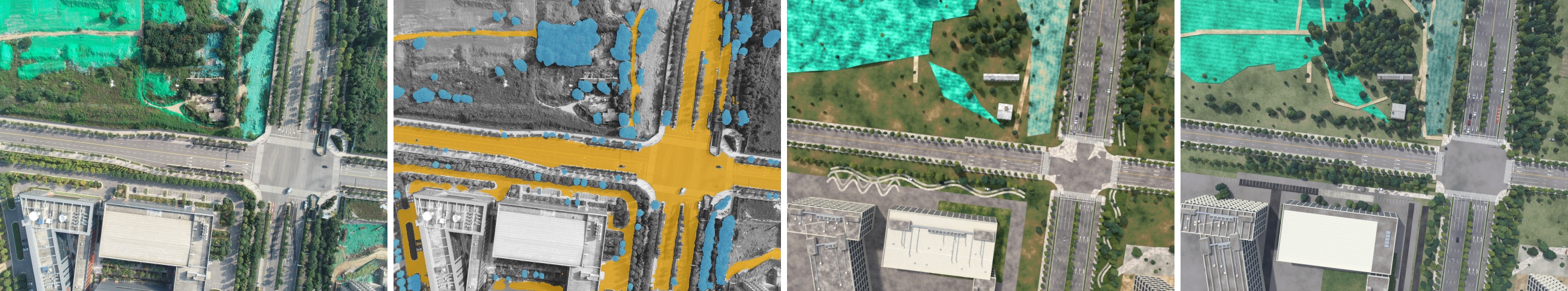}}

\newcommand{\gridstyle}{\centering\setlength{\tabcolsep}{1.4pt}\renewcommand{\arraystretch}{1.05}\sffamily\small}

\newcommand{\groundgrid}{%
\begin{figure}[H]\gridstyle
\begin{tabular}{@{}lcccc@{}}
 & Photograph & Camera Only & Sparse & Dense \\[2pt]
\rowinput{tables/ground-views.tex}
\end{tabular}
\caption{\textbf{Qualitative comparison of geometric priors.} GPT-6.3 Astra uses the same photographs and Perception tools throughout. At S7 the rectangular landing in Camera Only becomes curved with Sparse input. Dense also recovers the wall panels behind it.}\label{fig:grounding}
\end{figure}}

\newcommand{\agentgrid}{%
\begin{figure}[H]\gridstyle
\begin{tabular}{@{}lccccc@{}}
 & Photograph & GPT-6.3 Astra & GPT-6 Astra & Kimi K3.1 Pro & DeepSeek Flash \\[2pt]
\rowinput{tables/agent-views.tex}
\end{tabular}
\caption{\textbf{Cross-model comparison with Sparse inputs.} Each agent constructs an independent program with Perception. Compare the spacing of roof units at S3, the width of the junction at S4 and the height of the landing at S7.}\label{fig:agents}
\end{figure}}
\newcommand{\parkpanel}[1]{\includegraphics[width=.31\linewidth]{placement-#1.jpg}}
\newcommand{\samthreepanel}[1]{\includegraphics[width=.31\linewidth]{placement-sam3-#1.jpg}}
\newcommand{\parkmarks}[1]{\marked{.31\linewidth}{placement-#1.jpg}{%
\pin{1}{.46}{.17}{.39}{.107}
\pin{2}{.14}{.33}{.085}{.27}
\pin{3}{.322}{.563}{.345}{.66}}}
\newcommand{\placementcase}{%
\label{sec:placement}
We traced the measurements used by three generators. The cases illustrate how the agent assigned observations to program parameters. Each pair of independent constructions also differs in other decisions.
\begin{figure}[H]\centering\small\sffamily
\setlength{\tabcolsep}{1.6pt}
\begin{tabular}{@{}ccc@{}}
SAM3 vehicle masks & SAM3 instance centers & Photograph C \\[2pt]
\samthreepanel{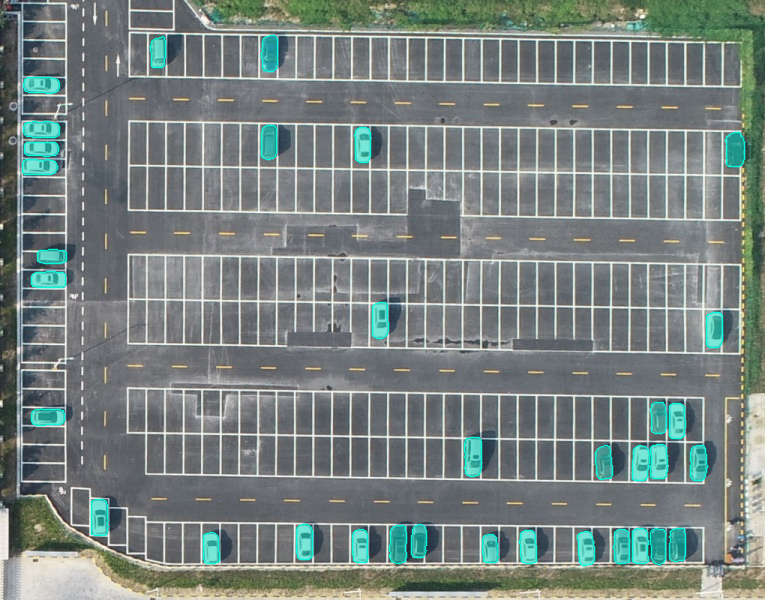}&\samthreepanel{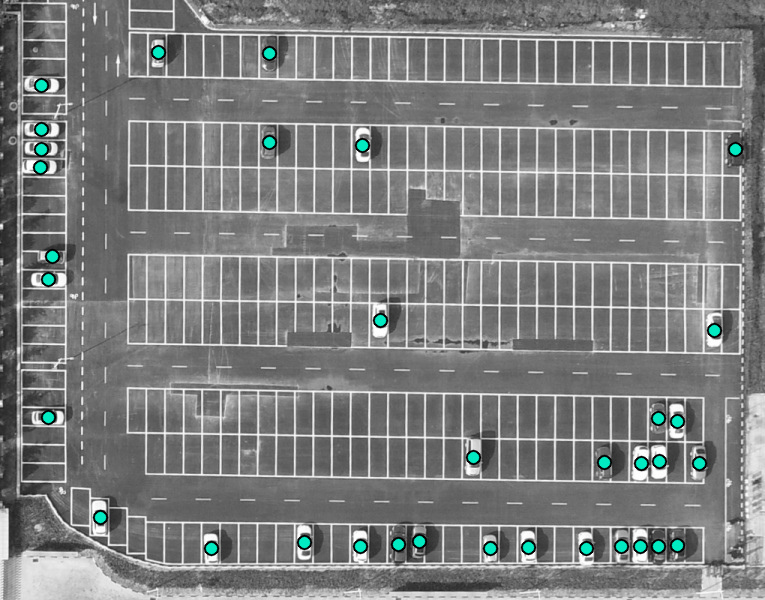}&\parkpanel{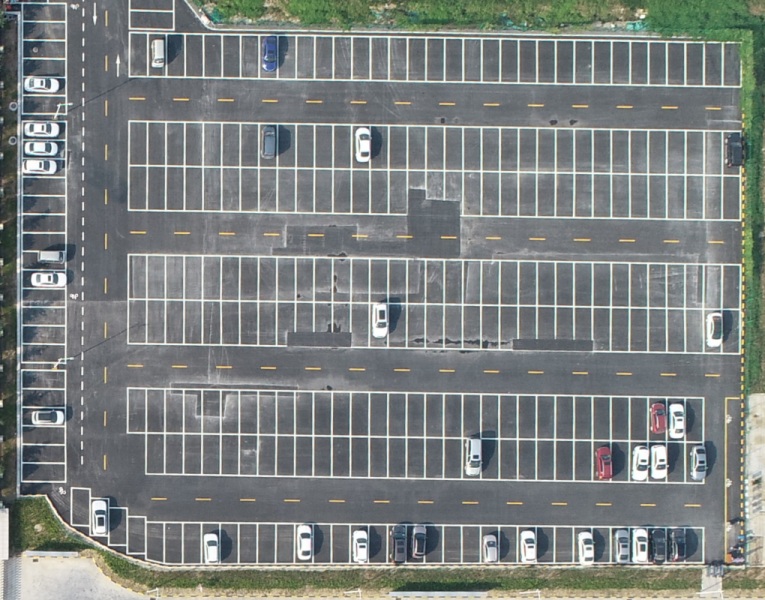}\\[3pt]
Photograph: C & Without P & With P \\[2pt]
\parkmarks{photo}&\parkmarks{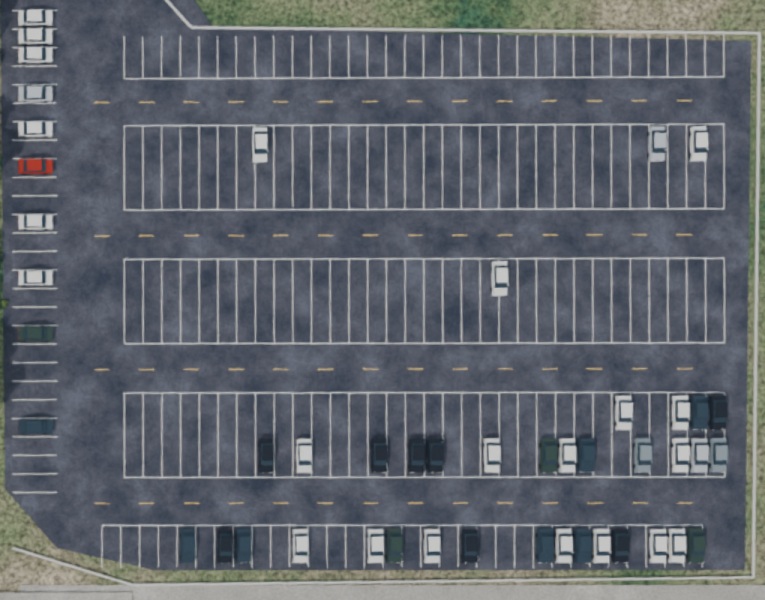}&\parkmarks{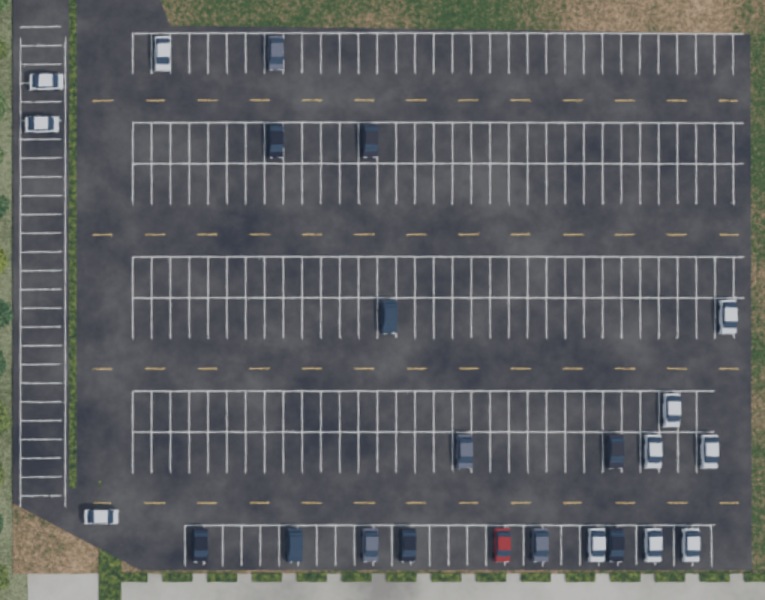}\\
\end{tabular}
\caption{\textbf{Perception-assisted instance placement.} Top: SAM~3 vehicle masks and instance centers from the same photograph. Bottom: photograph C and replays of two Dense programs with F disabled. The program with P restores the isolated pair (1), misses cars along the left edge (2) and leaves the empty bays clear (3). The top row uses the same crop as C to visualize the SAM3 evidence; the bottom row compares the photograph with two scene programs.}\label{fig:placement}
\end{figure}
\head{Vehicle placement (S4).} Without P, the generator samples a different occupancy probability for each row and adds individual vehicles. With P, the agent projects detection centers to local height estimates, infers heading from mask orientation, merges nearby candidates and aligns cars to the rows. Each of the 24 retained centers has a detection from another camera within 1.55 meters. The saved scenes contain 47 and 24 vehicles in this crop, respectively. Over the entire site, depth MAE rises from 1.653 to 1.821 meters with P.

\head{Canopy reconstruction (S1).} The agent combines masks with a height field, merges nearby proposals and checks them against vegetation masks. All 162 resulting horizontal positions match plant instances in the Dense scene. Of these, 161 project into vegetation masks in at least two views.}

\newcommand{\editgrid}{%
\begin{figure}[H]\gridstyle
\begin{tabular}{@{}lccccc@{}}
 & Photograph & Ordinary revision & Error (ordinary) & Spatial Feedback & Error (feedback) \\[2pt]
\rowinput{tables/windows.tex}
\end{tabular}
\caption{\textbf{Qualitative comparison of spatial refinement.} The maps show absolute depth error from black (zero) to yellow (3 m or more, including missing predictions). Gray marks missing reference depth. Outlines on the maps identify a local regression at S4 and a correction at S6.}\label{fig:edits}
\end{figure}}
\newcommand{\coveragetable}{%
\begin{table}[H]\centering\small
\caption{\textbf{Full-frame error reduction by target visibility.} Each difference is the error under ordinary revision minus the error under Spatial Feedback. Positive values favor Spatial Feedback. Bold marks the larger reduction between the two groups for each metric. Means give all seven sites equal weight.}\label{tab:coverage}
\renewcommand{\arraystretch}{1.12}
\begin{tabular*}{.96\linewidth}{@{\extracolsep{\fill}}lrrrrrr@{}}\toprule
 &\multicolumn{2}{c}{Check cameras}&\multicolumn{2}{c}{Covered: reduction}&\multicolumn{2}{c}{Other: reduction}\\
\cmidrule(lr){2-3}\cmidrule(lr){4-5}\cmidrule(lr){6-7}
Site & Covered & Other & LPIPS $\uparrow$ & MAE (m) $\uparrow$ & LPIPS $\uparrow$ & MAE (m) $\uparrow$ \\\midrule
\rowinput{tables/coverage.tex}
\bottomrule\end{tabular*}
\end{table}}

\newcommand{\roofcell}[2]{\includegraphics[width=.192\linewidth]{survey/roof-#1-#2.jpg}}
\newcommand{\roofrow}[3]{%
\roofcell{#1}{0}&\roofcell{#1}{1}&\roofcell{#1}{2}&\roofcell{#1}{3}&\roofcell{#1}{4}\\[-1pt]
\multicolumn{3}{r}{\scriptsize Masked depth MAE (m)} &\scriptsize #2 &\scriptsize #3\\[2pt]}
\newcommand{\roofcase}{%
\label{sec:roofs}
Without P, the Sparse program at S3 lays out parcels in rows and estimates heights from landmarks. With P, the agent fits footprints to SAM~3 roof masks from 19 photographs (Figures~\ref{fig:roof} and~\ref{fig:code}).
\begin{figure}[H]\centering\small\sffamily
\setlength{\tabcolsep}{1pt}
\begin{tabular}{@{}ccccc@{}}
Photograph & Roof masks & Fitted units & w/o P & with P \\[2pt]
\roofrow{69}{1.477}{\best{1.113}}
\roofrow{128}{1.457}{\best{1.178}}
\roofrow{41}{\best{1.499}}{1.543}
\end{tabular}
\caption{\textbf{Roof placement with Sparse inputs (S3).} Green shows the union of roof masks. Yellow lines project the fitted roof units into each photograph. The last two columns show independent programs. The error falls in the dense block and at the field edge, but rises on the street frontage in the last row.}\label{fig:roof}
\end{figure}
\begin{figure}[H]\centering
\colorbox{fog}{\begin{minipage}{.96\linewidth}\small
\textcolor{sea}{\sffamily\bfseries A. Estimate elevation and back-project a contour}\par
{\ttfamily z = np.median(zs) if len(zs) else h + 14.8\\
corn = back(j, ct[:, 0, :] + [x, y], z - 210) @ A}\par\smallskip
\textcolor{sea}{\sffamily\bfseries B. Store accepted footprints and instantiate the scene}\par
{\ttfamily homes.append([x, y, w - .16, d - .16, z, a])\\
for i, t in enumerate(np.load(W / 'homes.npy')):\\
\hspace*{2em}village(*t, i + 1)}
\end{minipage}}
\caption{\textbf{From image measurements to a scene program.} Abridged excerpts from the S3 program. In A, \texttt{zs} contains filtered landmark heights inside the mask, $h$ is the local ground elevation and 210 is a datum offset. In B, each record specifies a center, dimensions, elevation and orientation. The excerpts omit filtering and file I/O between stages.}\label{fig:code}
\end{figure}
\head{Cross-view support.} The agent ranks overlapping footprints by agreement in elevation and extent. Of 709 roof units, 664 contain height samples and 631 have multi-view support. A building may span several units.

\head{Depth and appearance.} Within the fitting masks, MAE falls from 1.937 to 1.607 meters (17 of 19 views improve). We average over shared valid pixels, then views. Across all 136 full frames, MAE falls from 2.150 to 1.791 meters (121 improve) and LPIPS from 0.5090 to 0.4968 (97 improve). DINO declines from 0.7486 to 0.7411. With Dense input, MAE rises from 1.369 to 1.562 meters (Table~\ref{tab:subset}).}

\begin{document}
\thispagestyle{empty}
\begin{center}
{\sffamily\bfseries\color{ink}\fontsize{24}{28}\selectfont\textcolor{sea}{SceneRecode:} Metric Grounding and Spatial Refinement\par}
{\sffamily\large\color{slate}Programmatic Reconstruction from Multiple Views\par}
\smallskip Lin Chen, Nuo Chen, Shuhui Bu
\end{center}
\begin{abstract}
A coding agent can write a scene program that looks plausible from one camera while placing shared structures at inconsistent metric locations. We introduce SceneRecode, a workflow that uses a survey's coordinate frame during both construction and revision. The construction pass grounds program parameters in sparse or dense geometric evidence and uses semantic masks to associate measurements with scene components. The revision pass, called Spatial Feedback, aggregates visual and depth residuals from several cameras in shared 3D cells and returns the highest-priority regions with supporting views. We evaluate 56 independently constructed programs across seven indoor and outdoor sites with 4,189 photographs. For GPT-6.3 Astra, adding dense geometry to sparse tracks reduces mean absolute depth error from 1.462 to 1.133 meters, a 22.5\% reduction, while mean LPIPS changes by 0.0002. Semantic masks improve visual similarity in the Dense setting but increase mean depth error by 9.35\%, exposing the association between image regions and procedural components as a source of error. We then revise identical copies of each Dense program with and without Spatial Feedback. Across 838 views reserved for revision checks, feedback reduces site-balanced depth error from 1.107 to 1.062 meters. The reduction is 0.149 meters in views that see the selected regions and 0.021 meters elsewhere. These results show how a shared metric frame supports both the placement of scene elements and the localization of program changes.
\end{abstract}

\begin{center}
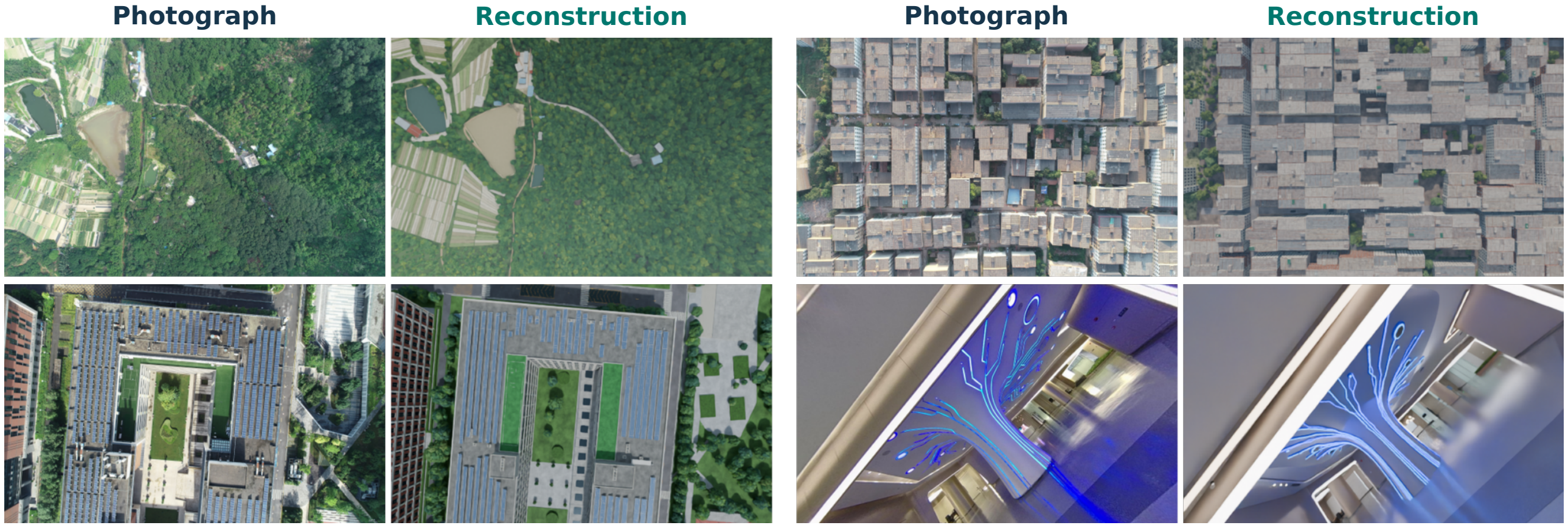

\heropanel
\captionsetup{hypcap=false}\captionof{figure}{\textbf{Multi-view scene reconstruction.} Photographs and matched renderings of a valley (S2), a settlement (S3), a campus (S5) and an exhibition hall (S6). GPT-6.3 Astra constructs one program per site from Dense inputs with Perception.}\label{fig:overview}
\end{center}
\vspace{10pt}
\noindent\colorbox{fog}{\begin{minipage}{\dimexpr\linewidth-2\fboxsep\relax}
\centering\sffamily\small\color{ink}\vspace{5pt}
\begin{tabular*}{.98\linewidth}{@{\extracolsep{\fill}}ccc@{}}
\bfseries Grounding: depth MAE & \bfseries Revision: depth MAE & \bfseries Target-visible check views \\
\large\best{1.789 $\rightarrow$ 1.133 m} & \large\best{1.107 $\rightarrow$ 1.062 m} & \large\best{7 of 7 sites} \\
Camera Only to Dense & Spatial Feedback enabled & Lower LPIPS and MAE \\
\end{tabular*}\par\vspace{3pt}
\end{minipage}}
\clearpage
\section{Introduction}
A scene program can reproduce the markings of a parking lot with a loop over rows and bays. The same loop can use a plausible density while placing the cars in the wrong bays. Reconstructing a particular environment requires the program to share the right regularities and preserve the right instance-level differences. A second camera constrains both choices because one program must explain the same structure in a common metric frame.

The same issue appears during revision. A wrong row spacing moves many cars together, while a missing car affects one bay and several projections. An agent that inspects one rendering at a time must decide whether a residual comes from a shared generator, an individual instance, or an occluding structure. That decision determines how far an edit propagates through the scene.

\begin{figure*}[t]
\centering\includegraphics[width=\linewidth]{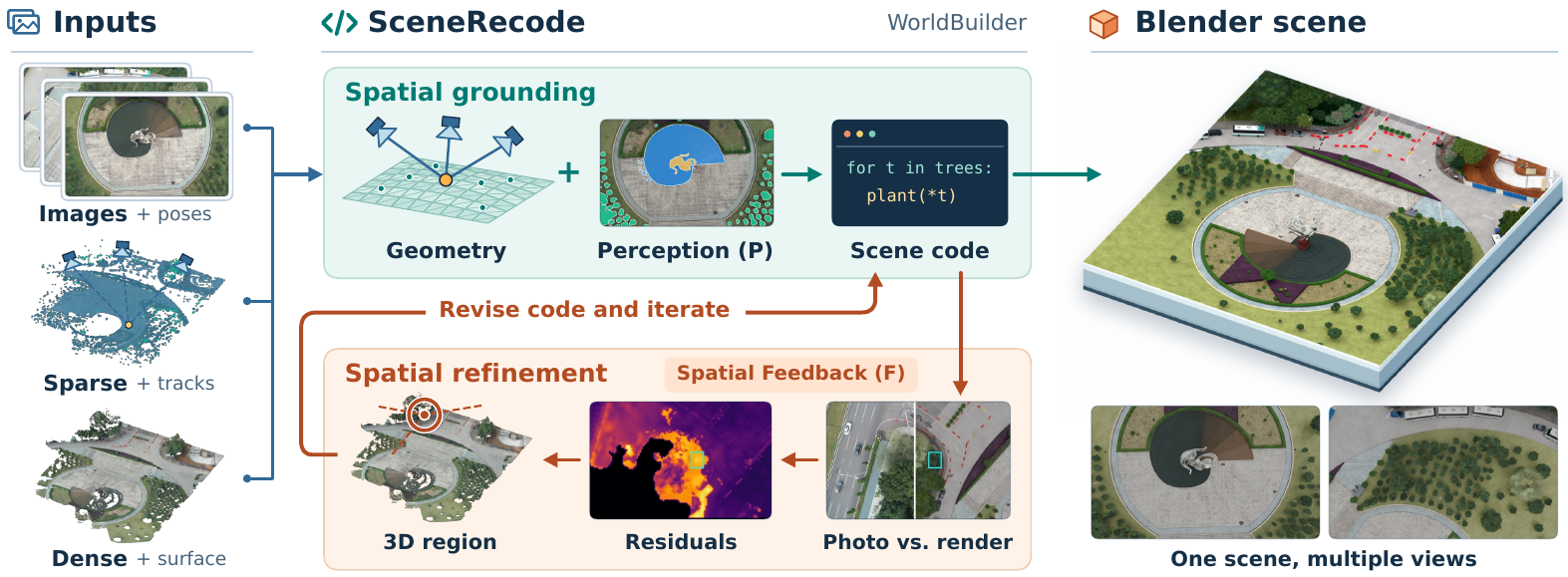}
\caption{\textbf{Overview of SceneRecode.} WorldBuilder coordinates measurements and code execution. During construction, the agent associates image regions with metric evidence. During revision, Spatial Feedback traces residuals from several cameras to a common location. The agent then changes a generator or an instance in the shared scene program.}\label{fig:pipeline}
\end{figure*}

SceneWright shows that coding agents can produce plausible outdoor scenes while misplacing structures, and that they use few frames from a dense survey video under its tested interface \citep{zhang2026scenewright}. We study a complementary question: how should a coding agent use the spatial evidence already available in a calibrated survey? A feature track constrains a landmark, a dense surface constrains visible depth, and a semantic mask suggests which measurements describe one component. These signals become useful when the agent turns them into parameters of one executable program.

\ours{} uses the survey frame twice (Figure~\ref{fig:pipeline}). During \emph{spatial grounding}, geometric evidence constrains where surfaces lie and Perception proposes measurements that may belong to a common component. During \emph{spatial refinement}, Spatial Feedback maps image and depth residuals to the surveyed surface. Residuals from several cameras can then identify one missing or misplaced structure, even when the current program has no surface at that location.

We organize the study around three questions. First, how much does geometric evidence improve program construction? Second, what does semantic association add once a metric workflow is available? Third, does a spatially localized feedback pass improve revisions of the same starting program? The experiments answer these questions in sequence. We compare Camera Only, Sparse and Dense evidence; then compare a cumulative construction workflow, written as $A\rightarrow A{+}B\rightarrow A{+}B{+}C$, where $A$ is direct construction, $B$ is the metric workflow, and $C$ is semantic Perception. Finally, we hold the Dense+$C$ program fixed and compare ordinary revision with revision guided by Spatial Feedback.

Our contributions are:
\begin{itemize}
\item a metric-grounded workflow for turning multi-view survey evidence into an executable scene program;
\item Spatial Feedback, which aggregates residuals in the shared 3D frame and returns spatially supported regions for program revision; and
\item an evaluation across 56 construction programs and paired revisions on seven real surveys, showing the geometric value of dense evidence, the conditional effect of semantic association, and the view-dependent effect of spatially guided revision.
\end{itemize}

\section{Related Work}
\head{Multi-view reconstruction.} Structure from motion associates features across views and estimates camera poses and landmarks \citep{sfm}. Multi-view stereo and surface reconstruction extend these measurements to dense surfaces \citep{mvs,poisson}. Neural radiance fields and Gaussian splatting fit scene representations for novel-view synthesis \citep{nerf,gs}. Our target is a program that generates geometry and materials. A survey surface can constrain the program during construction and supply a depth reference during evaluation. Comparing programs built with different geometric evidence measures how much the agent gains from those surface measurements.

\head{Program synthesis for inverse graphics.} CSGNet recovers a sequence of geometric operations from a shape \citep{csgnet}. LEGO-Anything uses projected extents and relative depth to check programs inferred from individual images \citep{li2026lego}. SceneAnything uses camera motion, depth and segmentation to coordinate reconstruction from video \citep{xue2026sceneanything}. In our setting, a generator can describe a family of objects across an entire site. A measurement constraining one parameter can affect projections well beyond the image in which it was taken.

\head{Coding agents for 3D modeling.} SceneEvolve uses feedback across development scenes to improve the procedure surrounding a model \citep{yao2026sceneevolve}. SceneWright compares agents and workflows on synthetic outdoor scenes with known geometry and labels, varying the density of image observations \citep{zhang2026scenewright}. We study how a coding agent uses evidence from a real survey to construct and revise its own program. Because the survey surface is an estimate, we report agreement with it separately from similarity to the photographs.

\section{Method}
\label{sec:method}
\subsection{Problem Formulation}
Let $\mathcal V=\{(I_i,\pi_i)\}_{i=1}^{N}$ denote photographs and cameras with intrinsics and poses $\pi_i=(K_i,R_i,t_i)$. Additional geometric evidence $\mathcal G$ can include sparse landmarks with tracks, dense point measurements and a mesh. WorldBuilder is the workflow through which the agent inspects the observations, runs host-side measurement scripts and executes Python generators in Blender. We write $C$ for the program, including the parameters it reads. For every camera,
\begin{equation}
 S=\operatorname{Exec}(C),\qquad
 (\widehat I_i,\widehat D_i)=\mathcal R(S,\pi_i).
 \label{eq:objective}
\end{equation}
The scene $S$ contains the same surfaces, materials and lights for every rendering. The camera determines which surfaces are visible. Two programs that agree in a single projection can predict different depths and different occlusions when the camera moves.

The agent can derive a height field or fit a plane from survey samples. Its generators must construct the surfaces in the delivered scene. The workflow prohibits importing survey meshes, projecting photographs onto geometry and copying observed colors to individual vertices or faces. Materials are procedural. The workflow permits image content on active electronic displays and on exterior backdrops visible through windows.

\begin{figure}[t]
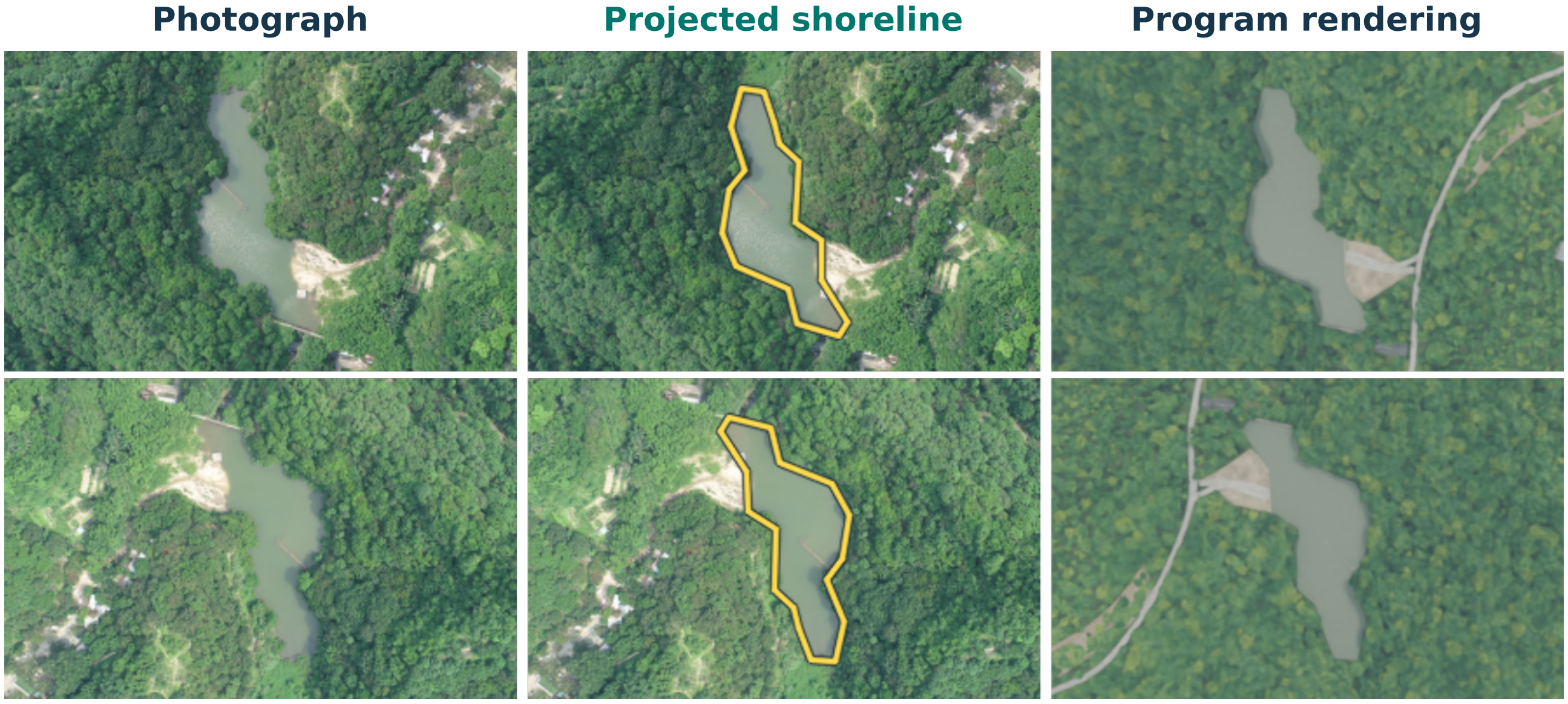

\centering\boundarypanel
\caption{\textbf{Multi-view boundary projection.} The program stores the shoreline of a pond at S2 as a single polygon. Projecting its vertices into two cameras places the clearing on opposite sides of the image. The straight segments approximate the irregular bank visible between the trees.}\label{fig:boundary}
\end{figure}

\subsection{Spatial Grounding}
\subsubsection{Geometric Localization}
For a homogeneous image coordinate $\tilde u$ and a world-to-camera pose, define the camera center and ray direction by
\begin{equation}
 c_i=-R_i^\top t_i,\qquad d_i(u)=R_i^\top K_i^{-1}\tilde u.
\end{equation}
The point $X_i(u,z)=c_i+z\,d_i(u)$ lies at optical-axis depth $z$. If a surface is locally horizontal at height $h$, the agent can intersect the ray with that plane using $z=(h-c_{i,z})/d_{i,z}$ when the denominator is nonzero and $z>0$. A track can instead constrain a landmark by triangulation. Nearly parallel rays leave depth uncertain even when the corresponding pixels are close to their reprojections.

A dense surface offers another way to choose $z$: the first intersection along the ray. This gives the visible surface at the pixel, which may belong to an occluder. To measure a partially visible object, the agent can estimate a support surface from nearby points and test the proposed boundary in a second camera. The distinction between a visible surface and a support surface also matters during revision (Section~\ref{sec:feedback}).

\subsubsection{Semantic Association}
Perception uses SAM~3 \citep{carion2025sam3} to produce concept-conditioned semantic and instance masks. The agent chooses photographs and concepts. A mask supplies a candidate set of pixels. To associate that set with metric measurements, a script can project tracked points $X_j$ into the image and collect those inside the mask $M$:
\begin{equation}
 \mathcal J_i(M)=\{j:\pi_i(X_j)\in M,\ j\text{ observed in }i\}.
 \label{eq:association}
\end{equation}
Here $\pi_i(X)$ denotes projection with camera $i$. For a roof, a script can filter the points by plausible height, take a median elevation and intersect rays through the mask boundary with the resulting plane. For a parked vehicle, the relevant measurements may instead be a center, a heading and a local road elevation. These are examples of choices the agent makes in code. The measurement interface supplies no fixed mapping from a category to a generator.

\begin{figure*}[t]
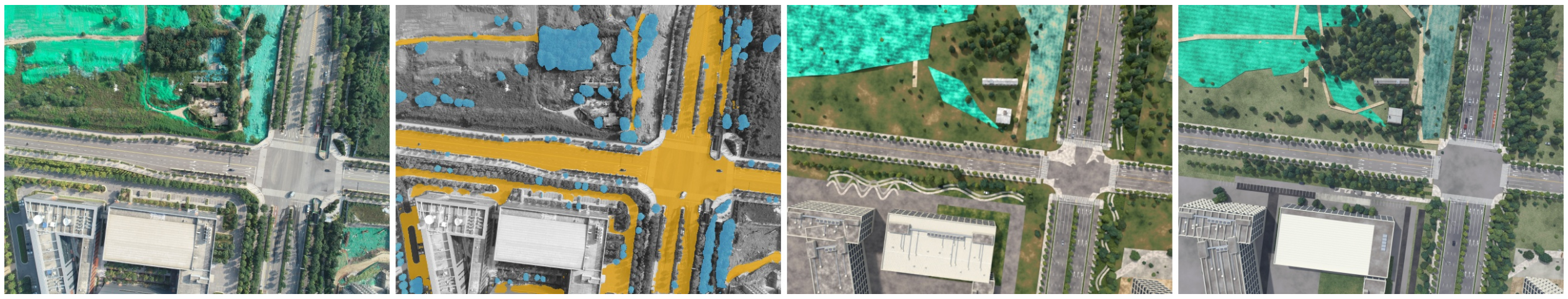

\centering\measurementpanel
\caption{\textbf{Mask-based measurement and reconstruction.} From left: photograph, mask overlay, earlier rendering and revised rendering. At the junction, the revised program reduces the white striping, although the outline still differs from the photograph.}\label{fig:measurements}
\end{figure*}

A single mask can join neighboring roofs, and two photographs may show the same vehicle. Reprojection, overlap in the survey frame and agreement in elevation provide ways to test those assignments. Figure~\ref{fig:measurements} illustrates a further ambiguity: a road mask can include the intersection and the approaches, while the program needs separate rules for the pavement and its markings.

\subsubsection{Procedural Scene Generation}
The agent chooses which measurements become shared parameters and which belong to individual instances. At S2, a list of vertices and a water elevation define the pond in Figure~\ref{fig:boundary}. Moving a vertex shifts the shoreline in every view that sees that part of the bank. At S3, a common building generator takes a separate footprint and elevation for each roof unit (Figure~\ref{fig:roof}). Changing one elevation leaves the neighboring units in place. A change to the generator can affect the entire settlement.

\begin{figure*}[t]
\centering\includegraphics[width=.90\linewidth]{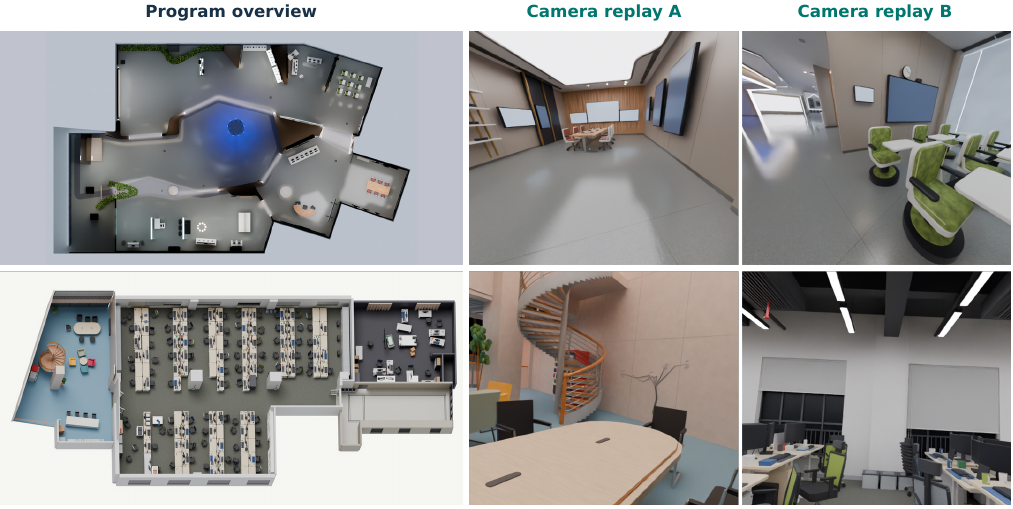}
\caption{\textbf{Indoor scene reconstruction.} Each row shows a cutaway and two renderings of one scene. The top row shows rooms around a central space. The bottom row shows the stair enclosure and repeated workstations. The evaluator uses the complete scene.}\label{fig:programs}
\end{figure*}

The agent executes the code in Blender, checks the resulting layout and compares renderings with the photographs. It can return to the measurements when a discrepancy appears in several views. Figure~\ref{fig:programs} shows two indoor layouts in which a partition affects visibility from several rooms.

\subsection{Spatial Refinement}
\label{sec:feedback}
An omitted surface creates a difficulty for error localization. A ray through the omission reaches the background in the generated scene. Attaching the error to that hit would send the agent to the background. Spatial Feedback instead attaches it to the first hit on the survey surface. When the survey captures the missing structure, residuals from several cameras can meet at its location.

\subsubsection{Visual and Geometric Residuals}
For an allowed view, the tool compares the current rendering with the photograph and the reference depth $D_i$. Let $f$ and $\hat f$ be corresponding final-layer patch features from DINOv3 ViT-S+/16 \citep{dino}. We compute $\min(1,2(1-\cos(f,\hat f)))$ at each patch and bilinearly upsample the result to obtain $e_i^v(u)$. Comparing features at corresponding positions retains evidence of displacement. For valid reference depth we combine the visual discrepancy with a depth term:
\begin{equation}
\begin{aligned}
 e_i^g(u)&=\min\left(1,\frac{|\widehat D_i(u)-D_i(u)|}{3\,\mathrm m}\right),\\
 e_i(u)&=\tfrac12\big(e_i^v(u)+e_i^g(u)\big).
\end{aligned}\label{eq:error}
\end{equation}
A missing prediction incurs $e_i^g=1$. We skip invalid reference depths. We sample every fourth pixel along both axes, starting at offset two.

\subsubsection{Multi-View Residual Aggregation}
Using the same ray geometry as in grounding, we assign the residual to a cubic cell with index
\begin{equation}
 b_i(u)=\left\lfloor T\big(X_i(u,D_i(u))\big)/s\right\rfloor .
\end{equation}
$T$ maps survey coordinates into the program frame. For each feedback camera we take the median valid survey depth. We set the cell width $s$ to 8\% of the median of these values, round to meters and clip to $[4,20]$ meters. We fix this width within a site in the paired study.

A nearby camera may contribute far more pixels than a distant one. We first average the errors in each cell separately for each camera, yielding $\bar e_{ib}$. Let $V_b$ contain the cameras with at least 16 samples in cell $b$. For $|V_b|\geq3$, the priority is
\begin{equation}
 q_b=\sqrt{\min(1,|V_b|/8)}\;\operatorname{median}_{i\in V_b}\bar e_{ib}.
 \label{eq:priority}
\end{equation}
The median gives each camera one contribution. The factor in front discounts cells with limited support. In descending order of priority, we select cells and suppress their horizontal neighbors within one grid step at every height. This spreads the evidence across the site but can hide a second error on another floor.

\begin{figure*}[t]
\centering\includegraphics[width=\linewidth]{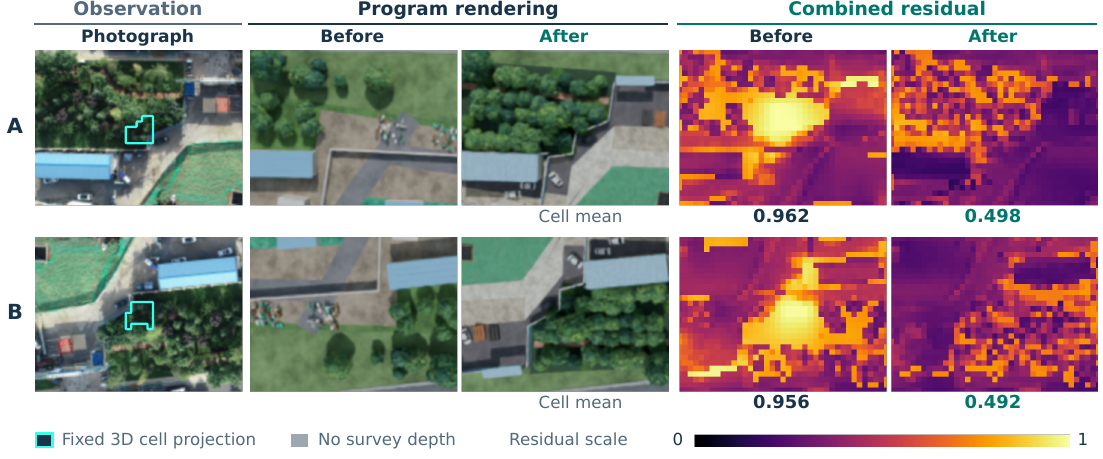}
\caption{\textbf{Cross-view residual localization and refinement.} Two edit cameras observe the same tree belt at S5. Cyan outlines in the photographs identify the projection of one fixed survey cell. The program restores the canopy beside the road. For the same cell, the mean residual falls from 0.962 to 0.498 in A and from 0.956 to 0.492 in B. Each pair compares the starting program with its revision using F, with a fixed crop and a common scale for Equation~\ref{eq:error}.}\label{fig:evidence}
\end{figure*}

\subsubsection{Feedback-Guided Program Refinement}
For each selected cell, the tool returns its metric bounds and the three supporting cameras with the highest cell means. A plan map shows the largest eligible median over height at each horizontal location. In Figure~\ref{fig:evidence}, two of these cameras reveal a gap in a tree belt. The program had excluded vegetation from the adjacent construction area. Revising the planting rule restored the canopy while keeping the access road clear.

After a parameter update, the agent can re-execute the program and recompute the residuals. Each update changes the shared scene, so a modification to one generator may affect projections outside the selected region.

\section{Experiments}
\subsection{Experimental Setup}
\label{sec:design}
We separate the study into construction and revision. Construction measures how an agent turns survey evidence into a scene program. Revision starts from a fixed program and measures how the agent chooses and applies code changes (Table~\ref{tab:design}).

\begin{table*}[tb]\centering\small
\caption{\textbf{Experimental design.} $A$ is direct construction, $B$ is the metric-guided workflow, $C$ is semantic Perception, and $F$ is Spatial Feedback during revision. All construction comparisons disable $F$. Each revision pair starts from the same Dense+$C$ program and uses the same edit photographs.}\label{tab:design}
\begin{tabular}{@{}p{.22\linewidth}p{.32\linewidth}p{.38\linewidth}@{}}\toprule
Comparison & Shared evidence & Added factor \\\midrule
Geometric evidence & Photos, poses, GPT-6.3, Perception & Camera Only / Sparse / Dense \\
Cumulative construction & Dense input, GPT-6.3 & $A$ / $A{+}B$ / $A{+}B{+}C$ \\
Coding model & Sparse input, Perception & Four agents \\
Revision & Dense+$C$ starting program, edit views & Ordinary / Spatial Feedback \\\bottomrule
\end{tabular}\end{table*}

\subsubsection{Datasets}
We use 4,189 photographs from five aerial and two indoor surveys. The aerial trajectories cross forests, housing and road networks. The indoor trajectories follow walkable paths, so many cameras may see the same side of a partition. All sites provide pinhole cameras and images in COLMAP format. For aerial captures, structure from motion with GPS-constrained bundle adjustment supplies poses and sparse tracks. Multi-view stereo and Poisson reconstruction produce the survey surface used for geometric evidence and depth evaluation \citep{sfm,mvs,poisson}. Indoor captures provide registered images and laser-derived surfaces. When an export omits tracks, we triangulate matched image features at the supplied poses. The evaluator casts rays against each survey surface to obtain first-surface depth.

\subsubsection{Reconstruction Protocol}
\head{Geometric priors.} Camera Only supplies photographs, intrinsics and poses. The agent can match features and triangulate landmarks. Sparse adds reconstructed 3D points and their image tracks. Dense further adds a surface and dense point measurements, supplied as a point cloud or mesh vertices. Camera Only and Sparse exclude dense reconstruction and external depth estimates. We hold the photographs, GPT-6.3 Astra, WorldBuilder and Perception fixed. These conditions change the geometric evidence associated with a ray while keeping the camera trajectory fixed.

\head{Cumulative construction.} We compare three Dense conditions. $A$ receives a direct task description. $A{+}B$ adds the metric workflow, including measurement and render inspection. $A{+}B{+}C$ also enables Perception, which supplies semantic and instance masks for selected photographs. All three construction conditions disable Spatial Feedback. This ordering separates the gain from a metric workflow from the effect of semantic association within that workflow.

\head{Coding models.} GPT-6.3 Astra, GPT-6 Astra, Kimi K3.1 Pro and DeepSeek V4.1 Flash each construct a program from Sparse inputs with Perception. These runs use the same data and tool interface. Appendix~\ref{sec:subset} examines an additional Sparse control without Perception at five sites.

\subsubsection{Refinement Protocol}
GPT-6.3 Astra iteratively revises two identical copies of its own Dense+$C$ program. We verify the project digest before revision. Both variants retain access to Perception, survey geometry and the same edit photographs. The ordinary variant selects three regions and their supporting views from its own inspection. The Spatial Feedback variant receives three spatially separated regions ranked from residuals aggregated across the edit views, together with their metric bounds and supporting panels (Section~\ref{sec:feedback}). We evaluate both final programs at the same cameras.

\head{View partitioning.} Construction can use all images. For revision we sort image identifiers within each site and withhold every fifth photograph starting with the third. The agent and the ranking tool can inspect the remaining 3,351 images. We use the 838 withheld photographs as revision check views. The starting program was constructed before this revision split, so these views measure the effect of revising from other cameras rather than a fully unseen reconstruction.

\subsubsection{Evaluation Metrics}
\head{Appearance.} We compare each rendering to its photograph using the average cosine similarity of corresponding DINOv3 patch features and AlexNet LPIPS \citep{lpips}. Higher DINO and lower LPIPS indicate closer agreement. LPIPS uses a different feature extractor from the feedback tool.

\head{Geometry.} We report mean absolute depth error (MAE) in meters over pixels with valid rendered and reference depths. Valid depths are finite and strictly between 0.1 and 5,000 meters.

\head{Regional evaluation.} We freeze the union of the three cells selected on the starting program. Target and Outside average Equation~\ref{eq:error} over sampled pixels inside and outside that union. A check view contributes to Target when at least 16 samples fall inside it. We call these cameras \emph{covered}. We also evaluate full images for covered and other cameras separately. This distinguishes an improvement on selected pixels from a change visible across an entire frame.

\head{Metric aggregation.} We score full frames and average over eligible views within each site, then average the seven site means. Each site contributes equally regardless of trajectory length. We count input tokens including cached context and report generated tokens separately. Revision counts begin at the shared program and include all editing calls. Appendix~\ref{sec:policy} gives implementation details.

\clearpage
\subsection{Metric evidence anchors construction}
\label{sec:grounding-results}
\begin{table}[H]\centering
\caption{\textbf{Construction results.} Each block compares seven-site means. In and Out denote millions of input and thousands of output tokens per program. Cache is the pooled percentage of input tokens read from cache. \best{Bold} and \second{underline} mark first and second within each block.}\label{tab:construction}
\small\setlength{\tabcolsep}{4pt}\renewcommand{\arraystretch}{1.20}
\begin{tabular*}{\linewidth}{@{\extracolsep{\fill}}lrrrrrr@{}}\toprule
&\multicolumn{2}{c}{Appearance}&\multicolumn{1}{c}{Geometry}&\multicolumn{3}{c}{Token use}\\
\cmidrule(lr){2-3}\cmidrule(lr){4-4}\cmidrule(lr){5-7}
Configuration & DINO $\uparrow$ & LPIPS $\downarrow$ & MAE (m) $\downarrow$ & In $\downarrow$ & Cache & Out $\downarrow$\\
\rowinput{tables/main.tex}
\bottomrule\end{tabular*}
\end{table}

\head{Question.} How much does geometric evidence improve a program when the photographs, model and workflow remain fixed?

\head{Result.} With the same photographs and Perception access, GPT-6.3 Astra reduces mean depth MAE from 1.789 meters with Camera Only to 1.462 with Sparse tracks and 1.133 with Dense geometry. The two increments are similar in magnitude, 0.328 and 0.329 meters using unrounded values. Sparse tracks improve five of seven sites, whereas Dense improves all seven relative to Sparse. The median reduction from Camera Only to Dense is 0.418 meters.

\begin{figure}[H]\centering
\includegraphics[width=.99\linewidth]{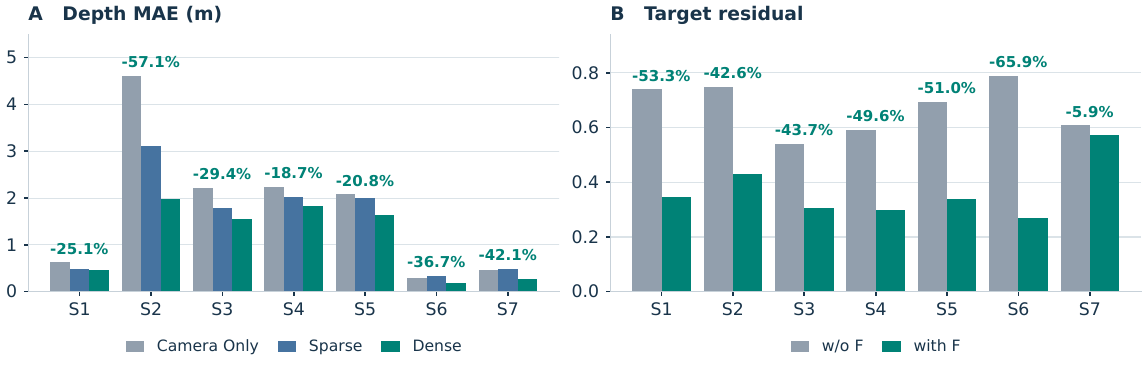}
\caption{\textbf{Site-level error changes.} The left panel compares Camera Only, Sparse and Dense construction. The right panel compares revision without and with Spatial Feedback inside fixed target cells. Percentages use unrounded site means.}\label{fig:bars}
\end{figure}

The depth result is consistent across sites, while appearance varies. From Sparse to Dense, depth MAE falls by 22.5\%, whereas mean LPIPS changes by only 0.0002. LPIPS improves at four sites and worsens at three, so the small site-balanced change is the result of opposing site-level effects rather than uniform visual invariance.

\groundgrid
The qualitative examples show the same pattern. Dense construction makes the field edge at S3 more continuous and changes the extent of the crowns at S1, while material and vegetation differences remain in several views. The complete site-level values are in Table~\ref{tab:sites-all}.

\subsection{Cumulative construction study}
\label{sec:construction-ablation}
The previous comparison varies geometric evidence. We next ask what the metric-guided workflow and semantic association add when Dense evidence is already available. The conditions form a cumulative sequence: $A$ is Direct construction, $A{+}B$ adds the metric workflow, and $A{+}B{+}C$ adds Perception. All three conditions disable Spatial Feedback.

\head{Question.} What changes when the agent receives a metric workflow, and what changes when it also receives semantic masks?

\head{Metric workflow.} The workflow reduces mean MAE from 1.343 meters in $A$ to 1.036 meters in $A{+}B$, a 22.9\% reduction. It lowers MAE at five of seven sites and increases output tokens by 21.6\%. This comparison measures the joint effect of measurement instructions, render inspection and the associated workflow tools.

\head{Perception.} Adding Perception changes the trade-off. DINO rises from 0.7543 to 0.7608 and LPIPS falls from 0.4929 to 0.4899, while depth MAE increases from 1.036 to 1.133 meters, a 9.35\% increase. DINO improves at four sites and LPIPS at three. Perception therefore helps the agent match visual structure, but the image-to-component association can move metric geometry in the wrong direction.

\begin{figure}[H]\centering
\includegraphics[width=.98\linewidth]{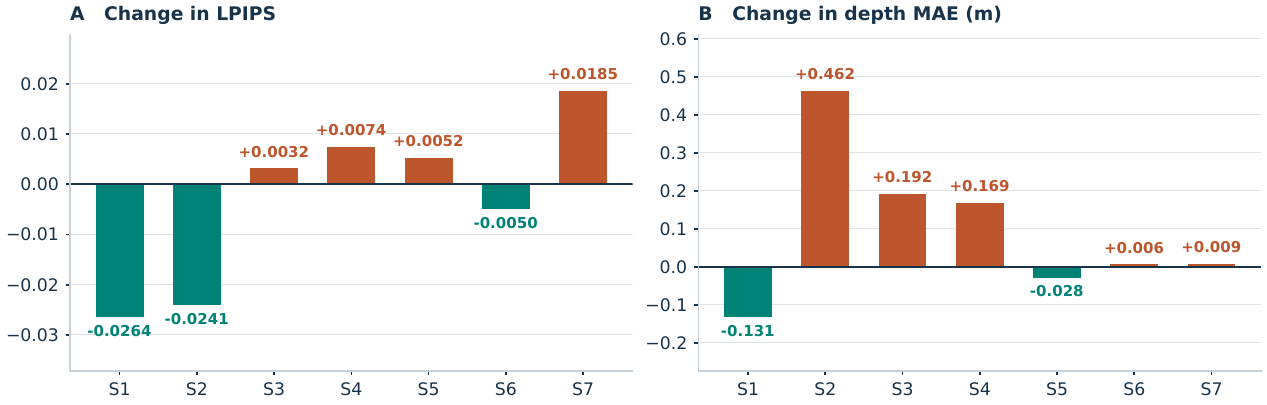}
\caption{\textbf{Perception in the cumulative construction study.} Each label gives the change after adding Perception to $A{+}B$. Teal denotes a reduction in error and orange an increase. LPIPS and depth MAE can move in opposite directions.}\label{fig:perception}
\end{figure}

The site-level scores identify where this trade-off arises. At S1, enabling Perception coincides with lower depth MAE at all 44 cameras and lower LPIPS at 41. At S2, LPIPS falls at 76 of 81 cameras while depth error increases at every camera. The S2 difference of 0.462 meters accounts for about 68\% of the net increase across the seven site means. The programs also differ in terrain, vegetation height and object placement, so these scores locate the effect without attributing it to a single generator.

\head{Measurement cases.} Perception assists different generators in different ways. At S4, vehicle masks provide centers and headings that the program can align to parking rows. At S3, roof masks provide candidate boundaries while sparse points constrain elevation. At S1, masks and a height field provide repeated canopy positions. These examples show how semantic measurements enter a program; they do not assume a fixed category-to-generator mapping.

\placementcase

\roofcase

\subsection{Spatial Feedback improves targeted revision}
\label{sec:revision}
The construction experiments show how evidence affects the starting program. We next hold that program fixed and test the refinement stage.

\begin{table}[H]\centering
\caption{\textbf{Paired revision evaluation.} GPT-6.3 Astra revises its own program at each site. Both variants retain Perception and use the same starting program and edit photographs. Full-frame scores use the revision check photographs. Target and Outside use the combined residual inside and outside the original high-error cells. In (millions) and Out (thousands) count editing tokens.}\label{tab:main}
\small\setlength{\tabcolsep}{4pt}\renewcommand{\arraystretch}{1.2}
\begin{tabular*}{\linewidth}{@{\extracolsep{\fill}}llrrrrrrr@{}}\toprule
&&\multicolumn{2}{c}{Appearance}&\multicolumn{1}{c}{Geometry}&\multicolumn{2}{c}{Spatial residual}&\multicolumn{2}{c}{Token use}\\
\cmidrule(lr){3-4}\cmidrule(lr){5-5}\cmidrule(lr){6-7}\cmidrule(lr){8-9}
Site & Variant & DINO $\uparrow$ & LPIPS $\downarrow$ & MAE (m) $\downarrow$ & Target $\downarrow$ & Outside $\downarrow$ & In $\downarrow$ & Out $\downarrow$\\\midrule
\rowinput{tables/paired.tex}
\bottomrule\end{tabular*}
\end{table}

\head{Question.} Does Spatial Feedback improve a revision beyond ordinary inspection of the same starting program?

\head{Full-frame result.} With Spatial Feedback, mean depth MAE falls from 1.107 to 1.062 meters, a 4.1\% reduction. DINO rises from 0.7652 to 0.7701 and LPIPS falls from 0.4825 to 0.4781. Each metric favors Spatial Feedback at six of seven sites, with different exceptions. The result measures the complete feedback pass, including region ranking, diagnostic panels and the instructions that accompany them.

\head{Regional result.} The combined residual falls by 45.7\% inside the selected cells and 2.7\% elsewhere. Both means fall at every site. At S2, target residual falls from 0.748 to 0.430 even as full-frame depth MAE increases by 0.029 meters. The regional score captures the location selected for revision; the full-frame score also includes surfaces that the agent may change while repairing the scene.

\head{Revision cost.} The Spatial Feedback variant uses 11.3\% fewer input tokens and 2.0\% fewer output tokens per site on average. These token counts describe model usage; residual rendering and feature extraction add computation outside the token totals.

\begin{figure}[H]\centering
\includegraphics[width=.98\linewidth]{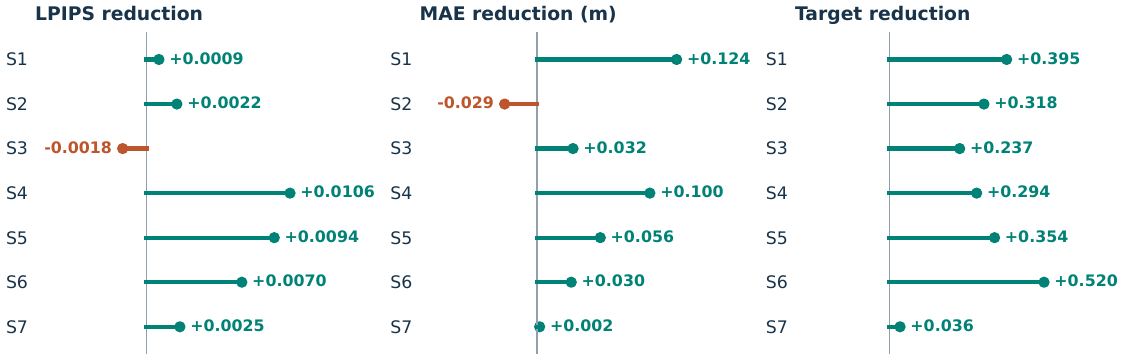}
\caption{\textbf{Per-site effects of Spatial Feedback.} Positive values favor Spatial Feedback. LPIPS and depth MAE refer to whole revision check images. At S2, the target residual decreases while full-frame depth MAE increases.}\label{fig:effects}
\end{figure}

\editgrid
At S6, Spatial Feedback leads the agent to close a recessed wall behind the planter, removing a bright patch in the depth residual. The S4 roadside example shows a local regression despite a lower site-wide MAE. These cases illustrate why the selected region and the complete frame should be reported together.

\subsection{Cross-view effects of a spatial revision}
If a revision changes a physical structure, the change should be visible from other cameras that see the same structure. We test this relation with 838 revision check cameras. The agent and Spatial Feedback can inspect the remaining photographs, while the check cameras are used only after revision. The starting program was built with the complete survey, so this experiment measures revision across cameras rather than reconstruction from unseen observations.

\coveragetable

\head{Region visibility.} At each of the seven sites, cameras that see the selected regions show larger reductions in both errors than the other cameras. Across sites, LPIPS falls by 0.0259 in covered views and by 0.0008 elsewhere. The corresponding depth reductions are 0.149 and 0.021 meters. The largest difference occurs at S6, where three cameras meet the coverage criterion. Excluding S6, the mean depth reductions remain 0.115 and 0.024 meters.

\begin{figure}[H]\centering
\includegraphics[width=.97\linewidth]{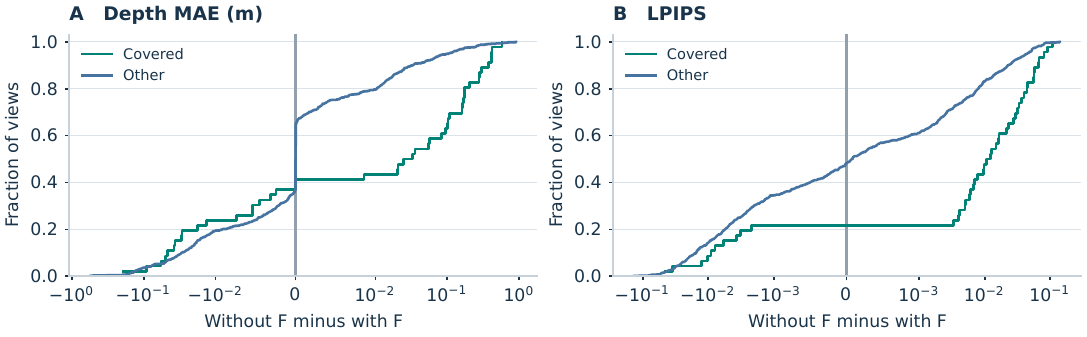}
\caption{\textbf{Distribution of paired view differences.} Each curve gives the fraction of revision check views with a difference at or below the horizontal coordinate. Positive differences favor Spatial Feedback. The horizontal scale is linear near zero and logarithmic in both tails.}\label{fig:distribution}
\end{figure}

Among the 46 covered cameras, LPIPS improves at 36 and depth MAE at 27; both improve at 24. Across all 838 cameras, depth MAE falls at 357, rises at 357 and ties at 124. These counts give each camera equal weight, while the site-balanced means capture the magnitude of changes and give each survey equal weight.

\subsection{Model variation and resource use}
\label{sec:agents}
The preceding comparisons hold the coding model fixed. We next give four agents the same Sparse evidence and Perception tools. Each model starts from the survey and writes its own program. Table~\ref{tab:construction} reports the site-balanced scores.

\begin{figure}[H]\centering
\includegraphics[width=.94\linewidth]{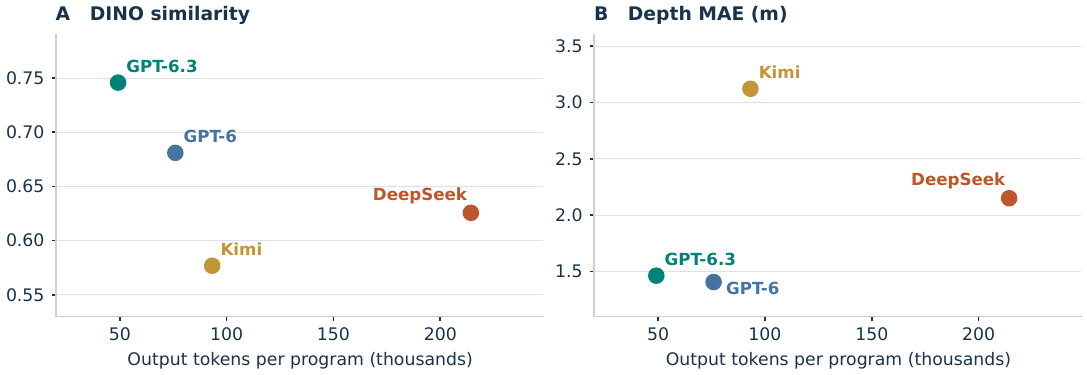}
\caption{\textbf{Reconstruction quality and token usage.} Each point averages seven Sparse constructions. GPT-6.3 Astra has the highest DINO similarity and generates the fewest tokens. GPT-6 Astra achieves the lowest mean depth MAE.}\label{fig:cost}
\end{figure}

\head{Question.} Do the construction trends depend on one coding model?

\head{Result.} Model rankings depend on the metric. GPT-6.3 Astra leads on DINO and LPIPS at every site and generates the fewest tokens, with a mean of 49.2 thousand. GPT-6 Astra achieves the lowest mean MAE at 1.405 meters. GPT-6.3 Astra has lower MAE at four sites, but its largest loss is 1.113 meters; removing that site reverses the mean ranking. Kimi K3.1 Pro and DeepSeek V4.1 Flash use more output tokens and obtain lower visual and depth scores overall.

\agentgrid
Cache reads account for 94.7--98.7\% of Sparse input tokens. Excluding cached reads leaves about 0.407 million input tokens per site for GPT-6.3 Astra and 0.386 million for GPT-6 Astra. Output volume and cache reuse describe different parts of cost, so these comparisons should be read as model-level variation rather than a token-scaling experiment.

\clearpage
\section{Discussion and Limitations}
\head{What the construction study establishes.} Dense survey geometry improves agreement with the reference surface at all seven sites. The cumulative workflow comparison then separates two effects within Dense construction: the metric workflow lowers depth error, while Perception improves visual similarity and can change metric placement. The site-level variation, especially at S2, shows that masks become useful only after the agent assigns their measurements to appropriate procedural components.

\head{What the revision study establishes.} Spatial Feedback improves the selected residual regions and yields larger full-frame gains in cameras that see those regions. The paired comparison measures the complete feedback pass, including residual aggregation, region ranking, diagnostic panels and revision instructions. The target score shares the residual definition used for selection, so the covered-view analysis is the main evidence for cross-camera effect.

\head{Reference geometry.} Dense inputs expose an estimated survey surface, and the same survey surface supplies reference depth. Smoothing, missing surfaces and registration errors can affect both construction and evaluation. We therefore interpret depth MAE as agreement with the survey geometry. The appearance metrics provide a separate comparison with the photographs.

\head{View access and scope.} Construction uses all photographs. The revision check views are withheld only during revision and were available when the starting program was built. They measure whether a code change becomes visible from other cameras, rather than whether the entire scene can be reconstructed from unseen views. Each condition has one run per site, and neighboring cameras are correlated. The paired feedback study uses GPT-6.3 Astra; the model comparison concerns Sparse construction.

\section{Conclusion}
SceneRecode uses a shared survey frame to connect scene-program parameters, observations and code revisions. Dense geometric evidence improves metric reconstruction across the seven sites. A metric workflow reduces depth error, while semantic perception improves visual similarity and introduces site-dependent placement changes. During revision, Spatial Feedback localizes residuals in the same frame and directs the agent toward regions supported by several cameras. Cameras that see those regions show larger reductions in both LPIPS and depth error. Together, the results describe a practical division of labor: geometry anchors construction, semantic association organizes measurements, and spatial residuals guide program repair.

\section*{Impact Statement}
Scene programs can support simulation and planning. They can also reveal sensitive layouts or give an inferred structure the appearance of a measured one. Sharing imagery and derived assets requires permission and a privacy review. Safety-critical use requires independent validation of physical dimensions.

\section*{AI Disclosure Statement}
Coding agents generated and revised the evaluated scene programs. Generative AI also assisted with research ideation, experimental design, software implementation, data analysis, literature synthesis, figure preparation and substantial manuscript drafting.

\begingroup\small\setlength{\bibsep}{3pt}
\bibliographystyle{plainnat}
\bibliography{references}
\endgroup
\clearpage\appendix
\section{Per-Site Reconstruction Results}
\begin{table}[H]\centering
\caption{\textbf{Site-level reconstruction metrics.} Within a block, compare programs down each column. \best{Bold} marks the best value and \second{underline} the runner-up at the displayed precision. Repeated rows connect comparisons. The final column gives equal weight to all sites.}\label{tab:sites-all}
\setlength{\tabcolsep}{7pt}\renewcommand{\arraystretch}{1.00}
\resizebox{\linewidth}{!}{\begin{tabular}{@{}lrrrrrrrr@{}}\toprule
 &\multicolumn{5}{c}{Aerial surveys}&\multicolumn{2}{c}{Indoor surveys}&\\
\cmidrule(lr){2-6}\cmidrule(lr){7-8}
Configuration & S1 & S2 & S3 & S4 & S5 & S6 & S7 & Mean \\
\rowinput{tables/site.tex}
\bottomrule\end{tabular}}
\end{table}
The two steps in geometric support differ most clearly at S6 and S7. Sparse landmarks increase MAE slightly at these sites, whereas the dense surface reduces it at both. All five aerial sites improve at each step. The indoor and aerial surveys also differ in acquisition method and typical viewing distance, so the comparison cannot isolate a sensor effect.
\clearpage

\section{Evaluation Protocol}
\label{sec:details}
The site identifiers in the image grids also index the score files. Construction uses every photograph in its site. The edit and check columns partition this same set for revision. The longest trajectory supplies 678 of the 838 check photographs, so an average over all photographs would give one site most of the weight.

\begin{table}[h]\centering\small
\caption{\textbf{View counts by split.} Both revision variants use the same split. The number of check cameras that cover a fixed target is reported in Table~\ref{tab:detail}.}\label{tab:sites}
\begin{tabular*}{.74\linewidth}{@{\extracolsep{\fill}}lrrr@{}}\toprule
Site & Construction & Edit & Check \\\midrule
\rowinput{counts.tex}
\midrule Total & 4,189 & 3,351 & 838 \\\bottomrule
\end{tabular*}\end{table}

\subsection{Pixel and View Eligibility}
The survey surface determines which cell each sampled pixel belongs to, even if a program changes which surface is visible. We use the union of the starting cells for both variants. The 16-sample criterion applies to Target; Outside uses available complementary samples. Full-frame metrics include the complete image. A check camera with fewer than 16 target samples can still show a neighboring surface or an object selected later in the revision.

\begin{table}[h]\centering\small
\caption{\textbf{Global and regional error.} MAE uses full check images. Target and Outside use the combined residual in Equation~\ref{eq:error}. Bold marks the lower error within each pair.}\label{tab:detail}
\begin{tabular*}{.99\linewidth}{@{\extracolsep{\fill}}lrrrrrrrr@{}}\toprule
 & & & \multicolumn{2}{c}{MAE (m) $\downarrow$} & \multicolumn{2}{c}{Target $\downarrow$} & \multicolumn{2}{c}{Outside $\downarrow$} \\\cmidrule(lr){4-5}\cmidrule(lr){6-7}\cmidrule(lr){8-9}
Site & Check & Covered & Ordinary & Feedback & Ordinary & Feedback & Ordinary & Feedback \\\midrule
\rowinput{pairs.tex}
\bottomrule\end{tabular*}\end{table}

\subsection{Site-Level Aggregation}
\label{sec:controls}
For a view metric $m_{sic}$ in condition $c$ we report $\frac{1}{7}\sum_s |V_s|^{-1}\sum_{i\in V_s}m_{sic}$, where $V_s$ denotes the eligible cameras at site $s$. For cross-view transfer we average separately within each target visibility group. Relative changes use the unrounded means.

\clearpage
\section{Implementation Details}
\label{sec:policy}
\begin{algorithm}[h]
\caption{Spatial feedback for program $C$}
\begin{algorithmic}[1]
\REQUIRE Edit cameras, photographs, survey depths, frame transform $T$, fixed cell width $s$
\STATE Execute $C$ to obtain a shared scene and initialize an empty region list $B$
\FOR{each edit camera $i$}
\STATE Render color and depth; compute Equation~\ref{eq:error}
\FOR{each sampled pixel $u$ with valid survey depth}
\STATE $b\gets\lfloor T(c_i+D_i(u)d_i(u))/s\rfloor$
\STATE Accumulate the sum and count of residuals for $(i,b)$
\ENDFOR
\STATE Retain $\bar e_{ib}$ for each cell with at least 16 samples from $i$
\ENDFOR
\STATE Score cells supported by at least three cameras using Equation~\ref{eq:priority}
\FOR{each eligible $b$ in descending order of priority}
\IF{$\|b_{xy}-a_{xy}\|_\infty>1$ for every $a\in B$}
\STATE Append $b$ and retain the three cameras with the highest cell means
\ENDIF
\STATE Stop when $|B|=3$
\ENDFOR
\STATE \textbf{return} bounds, camera panels and plan map for $B$
\end{algorithmic}
\end{algorithm}

\head{Rendering protocol.} We render at 512 pixels wide and preserve aspect ratio up to rounding. We scale each row of the intrinsic matrix to the corresponding output dimension and sample at $(x+0.5,y+0.5)$. The Blender camera basis in the survey frame is $R_i^\top\operatorname{diag}(1,-1,-1)$. If a program uses a local frame, we apply its recorded transform to the camera and report depth in survey units. We use Cycles with four samples, four bounces, a fixed seed, Open Image Denoise and AgX. For DINO extraction we resize the height to the nearest multiple of 16.

\head{Program provenance.} We record the builder and source digest before copying the program. The same model edits both copies. A revision can affect objects beyond a selected cell, so we replay the complete saved program. The paired comparison includes the evidence panels and prioritization instructions supplied with the ranking.

\head{Token accounting.} Input totals include cache reads and cache creation. The cache percentage divides pooled cache reads by pooled input tokens. Tokenizers differ between models. Rendering, perception inference and residual computation consume additional resources outside the token counts.

\head{Reproducibility.} The records identify site, camera, model and split. From the source directory, run \texttt{python3 scores/summarize.py}, followed by \texttt{python3 scores/comparisons.py}, to check the tables. One sparse construction required an external correction to a nonterminating loop.

\clearpage
\section{Perception Across Geometric Priors}
\label{sec:subset}
At S3, Perception lowers depth error with Sparse input and raises it with Dense input (Section~\ref{sec:roofs}). We examine how often this reversal occurs across the five sites with all four configurations. This analysis uses five additional constructions without P and covers 755 photographs per configuration. Table~\ref{tab:construction} reports the seven-site comparison separately.

\begin{table}[H]\centering\small
\caption{\textbf{Perception ablation by geometric prior.} Each row compares two independent GPT-6.3 Astra constructions on the same photographs. Both use the metric-guided workflow and omit Spatial Feedback. Bold marks the better score within each horizontal pair. We report all five sites with a complete set of four conditions.}\label{tab:subset}
\renewcommand{\arraystretch}{1.14}
\begin{tabular*}{.96\linewidth}{@{\extracolsep{\fill}}llrrrrrr@{}}\toprule
&&\multicolumn{2}{c}{DINO $\uparrow$}&\multicolumn{2}{c}{LPIPS $\downarrow$}&\multicolumn{2}{c}{Depth MAE (m) $\downarrow$}\\
\cmidrule(lr){3-4}\cmidrule(lr){5-6}\cmidrule(lr){7-8}
Site & Input & w/o P & with P & w/o P & with P & w/o P & with P \\\midrule
\rowinput{tables/subset.tex}
\bottomrule\end{tabular*}
\end{table}
\begin{figure}[H]\centering\includegraphics[width=.94\linewidth]{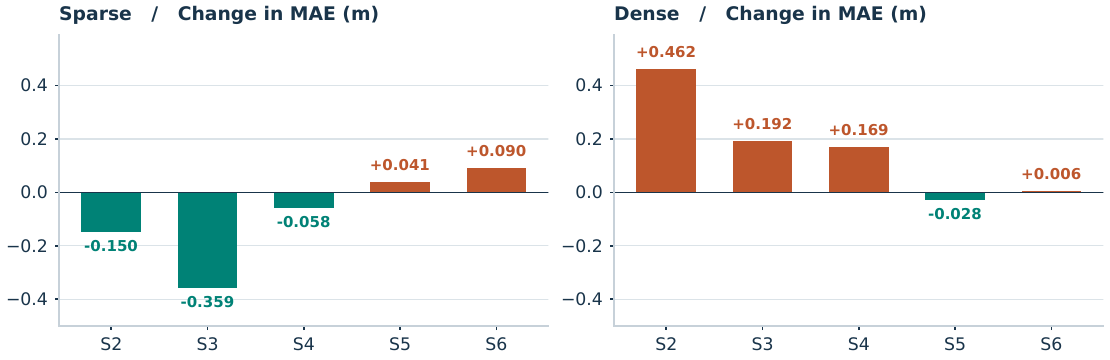}
\caption{\textbf{Depth error under Sparse and Dense inputs.} Bars give the change in depth MAE when P is enabled, in meters. Negative values indicate lower error. The sign reverses at S2 through S5.}\label{fig:interaction}
\end{figure}
\head{Sensitivity to geometric priors.} With Sparse inputs, P lowers LPIPS at four sites and depth MAE at three. At S2, S3 and S4, the change in MAE reverses under Dense inputs. At S5 it reverses in the other direction, while S6 shows a higher MAE with P under both inputs. The mixed outcomes limit the evidence for a general interaction. The roof example in Section~\ref{sec:placement} illustrates a specific use of masks when sparse points constrain elevation but leave a boundary underspecified.

\end{document}